\documentclass[a4paper,fleqn]{cas-dc}
\newcommand{\hide}[1]{}

\usepackage[authoryear,longnamesfirst]{natbib}
\usepackage{graphicx}
\usepackage{subcaption}
\def\tsc#1{\csdef{#1}{\textsc{\lowercase{#1}}\xspace}}
\tsc{WGM}
\tsc{QE}

\begin{document}

\let\WriteBookmarks\relax
\def\floatpagepagefraction{1}
\def\textpagefraction{.001}

\shorttitle{Utilizing Explainable AI Concepts}    

\shortauthors{}  

\title [mode = title]{Utilizing Explainable AI Concepts for Audio Emotion detection}

\tnotemark[1] 

\tnotetext[1]{} 

%
\author[1]{Eran Kaufman}

\cormark[1]


\ead{erankaufman@shenkar.ac.il}


\credit{Conceptualization of this study, Methodology}

\author[1]{Riva Shalom}


\ead{rivash@shenkar.ac.il}
\affiliation[1]{organization={Shenkar College},
           city={Ramat Gan},
            country={Israel}
            }

\author[2]{Lee-Ad Gottlieb}

\affiliation[2]{organization={Ariel University},
           city={Ariel},
            country={Israel}
         }

\ead{leead@ariel.ac.il}


\credit{}

\author[1]{Juan Elias}
\ead{ scripter.diabolica@gmail.com}

\author[2]{Ely Kozinets}
\ead{elikozinetz@gmail.com}

\author[2]{Noam Sayada}
\ead{noamsayada1@gmail.com}

\author[2]{Michal Elisha}
\ead{michalruth144@gmail.com}

















\begin{abstract}
This paper proposes a novel approach of concept-based explainability for auditory artificial intelligence systems. Unlike conventional methods, our approach provides human-interpretable explanations  by identifying explicit voice attributes that are both intuitive prosodic cues and also visually apparent in spectrograms. We demonstrate that our approach achieves definitive results.
This interpretable framework offers actionable insights into model-latent decision making processes and can be extended to various speech processing tasks, help debug the system, enhancing transparency and fostering trust in automated systems.
\end{abstract}


\begin{highlights}
\item We present a neural networks explanatory method in audio processing tasks.
\item This method uses human-interpretable prosodic cues that are perceived and understood.
\item It yields an importance vector over these prosodic cues, showing their decision role.
\item This helps programmers better understand and debug the NN or its training dataset.
\end{highlights}



\maketitle


\section{Introduction}

Explainable Artificial Intelligence (XAI) plays an important role in making AI-based decision-making more transparent, interpretable, and trustworthy. By providing insights into the factors underlying a model's predictions, XAI can help human users assess whether the model relies on meaningful evidence, facilitate model debugging, and support the identification of potential biases or spurious correlations. These capabilities are particularly important in high-stakes domains, including healthcare, law, transportation, and finance, where AI-assisted decisions may have significant consequences~\citep{XAAIreview:2024}.

XAI for auditory tasks has attracted growing attention in recent years, as discussed in detail in the related work section. However, an important question remains: \textit{to what extent can explanations generated for auditory models themselves be trusted?}~\citep{ICASSP2024}. This question motivates the pursuit of explanations that are not only computationally informative but also meaningful and verifiable by human users. In this work, we seek an explainability approach that provides both visual and acoustic interpretability, enabling users to relate a model's decision to recognizable characteristics of the underlying sound.

This approach is particularly important for auditory data, because explanations designed for other modalities do not necessarily translate naturally to sound. Akman and Schuller~\citep{XAAIreview:2024}, in their review of Audio Explainable Artificial Intelligence, noted that existing XAI approaches predominantly provide visual or textual explanations, while audio-based explanations remain comparatively underexplored. They further emphasize that auditory explanations can be intuitive for audio-based tasks and may offer greater expressive power in situations where interpreting a visual explanation requires substantial domain expertise. Consequently, an effective explanation for an auditory model should ideally be grounded in characteristics that can be perceived directly by human listeners.

\begin{figure*}[h]
\centering
\makebox[\linewidth][c]{\includegraphics[width=0.8\linewidth]{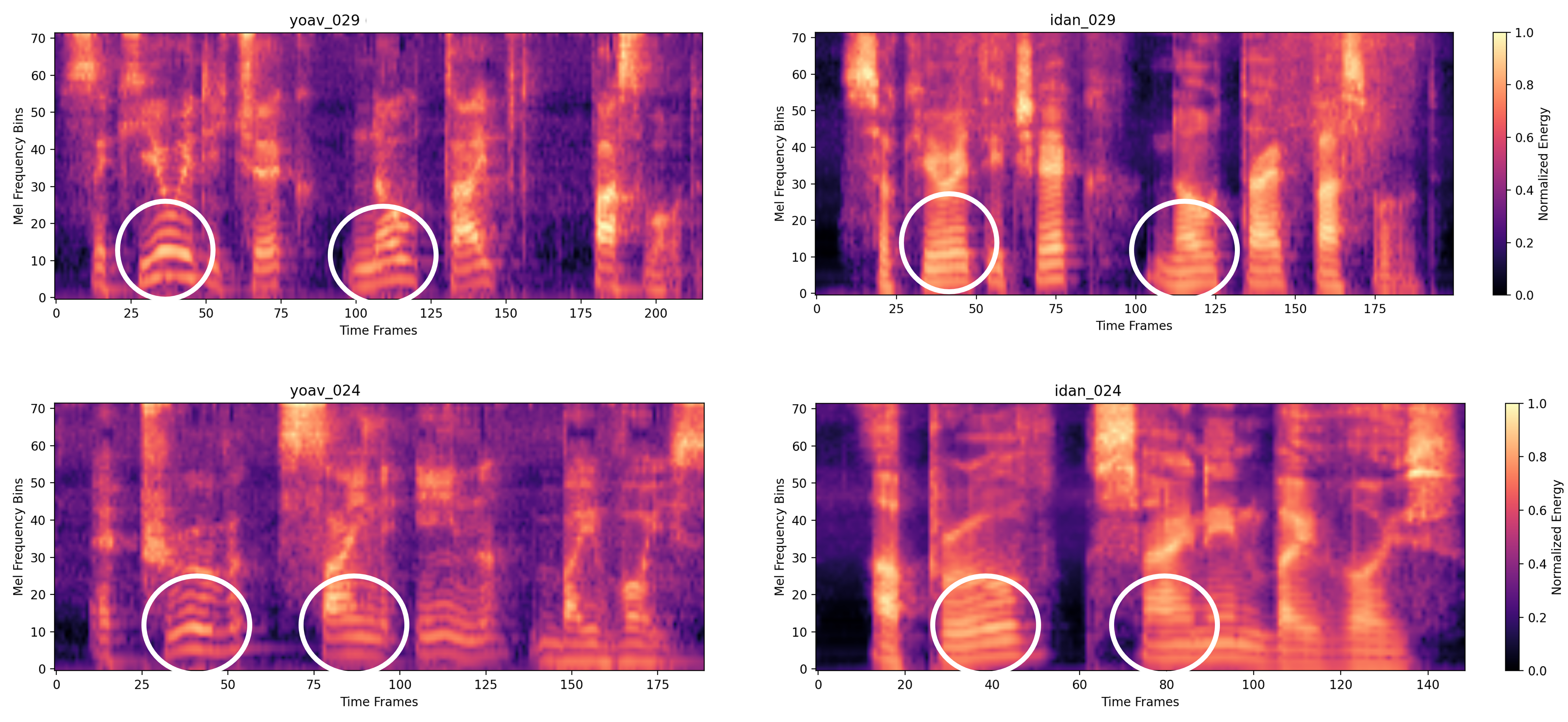}}
\caption{Spectrograms of two speakers (left and right columns) uttering two identical phrases (top and bottom rows), illustrating distinct acoustic patterns.}
\label{fig:speakerComparison}
\end{figure*}

Motivated by this perspective, we investigate whether acoustically meaningful characteristics can serve as human-interpretable concepts for explaining the decision process of deep learning models applied to auditory data. Specifically, we focus on acoustic features that manifest as recognizable patterns in both the audio signal and its time--frequency representation. Figure~\ref{fig:speakerComparison} illustrates this motivation using spectrograms of two speakers producing the same two phrases. The spectrograms exhibit distinct acoustic patterns: the speaker on the left displays wave-like variations in the spectral structure, corresponding to a vibrato-like auditory characteristic, whereas the speaker on the right exhibits comparatively straight and stable spectral patterns, corresponding to a more monotonic acoustic characteristic. These differences are highlighted by the circles in the figure.

Based on this observation, we conceptualize a set of predefined acoustic features, or \textit{concepts}, that are both cognitively interpretable and acoustically perceivable by human listeners. These concepts include spectral dilation, characterized by the widening and narrowing of spectral bandwidth; sustained pitch with moderate-to-high rising and falling contours; and systematic increases and decreases in intensity, corresponding to perceived loudness. We use these concepts as acoustically distinctive and human-interpretable representations of auditory characteristics and investigate their potential for explaining deep learning predictions in emotion recognition. Our aim is to move beyond explanations that merely identify influential regions of an audio representation, towards explanations expressed in terms of acoustic characteristics that humans can recognize and interpret.

\subsection{Related Work}

Explainable Artificial Intelligence (XAI) methods for auditory and audio-based systems have become increasingly diverse, with applications spanning clinical voice analysis, audio classification, deepfake detection, trustworthy AI, and text-to-audio generation~\citep{ICASSP2024,VoVeInterspeech2025,kumar2021Interspeach,kim2024speech,Wang2025,Parkinson2024JBHI,DeepFake:2024,Explainable:2025,Trust:2025,Kang2025AudioGenX,ALABI2026}. Several recent reviews have synthesized this rapidly expanding body of work and identified persistent challenges in developing explanations that are meaningful for auditory data~\citep{XAAIreview:2024,XAAIreview:2026,EmotionReview:2026}. In particular, Akman and Schuller~\citep{XAAIreview:2024} provide a foundational taxonomy distinguishing between generic XAI methods adapted to audio and approaches specifically designed for audio interpretation. Their analysis highlights the importance of explanation mechanisms that account for the temporal, frequency-dependent, and perceptual characteristics of sound, rather than directly transferring explanation techniques developed for other modalities. This distinction is particularly relevant to our work, which seeks to represent model behavior through acoustically meaningful concepts that can be both visually identified in spectrograms and perceptually recognized by human listeners.

\paragraph{Testing with Concept Activation Vectors (TCAV).}
TCAV, introduced by Kim et al.~\citep{TCAV2018}, is a global, concept-based XAI method designed to interpret the internal representations of deep neural networks in terms of human-understandable concepts. Unlike gradient-based or attention-based methods that typically highlight influential input features or regions, TCAV investigates whether a model's predictions are sensitive to predefined high-level concepts. For a given concept, such as texture, color, or shape, examples representing the concept and examples representing its absence or a contrasting concept are passed through the network to obtain their activations at a selected hidden layer. A linear classifier is then trained to distinguish the concept-related activations from the contrasting activations, and the normal vector of its decision boundary defines the corresponding Concept Activation Vector (CAV), representing a direction in the model's activation space associated with the concept.

The influence of a concept on a model's prediction is quantified using the TCAV score, which measures the directional sensitivity of the model's output along the corresponding CAV. Specifically, the score is based on the directional derivative of the model's prediction with respect to the concept direction in activation space. A high TCAV score therefore indicates that movement in the direction associated with a given concept tends to increase the model's prediction for the target class, providing a global measure of the model's sensitivity to that concept. In this way, TCAV enables model behavior to be expressed in terms of predefined concepts rather than individual low-level input features.

TCAV was originally developed and predominantly evaluated in the visual domain, where concepts such as colors, textures, and shapes can be readily defined using collections of example images~\citep{TCAV2018}. A well-known example is the use of the concept ``stripes'' to examine whether an image classifier relies on stripe-like visual characteristics when recognizing zebras. However, the underlying concept-based formulation is not inherently restricted to visual data. 

This property makes TCAV particularly relevant to auditory deep learning, where concepts can be defined in terms of acoustically meaningful characteristics rather than visual properties. Instead of asking whether a model relies on a visual concept such as ``stripes,'' an auditory application can ask whether its prediction is sensitive to a concept such as a particular pitch contour, spectral variation, or intensity pattern. Such concepts provide a potential bridge between the latent representations learned by deep neural networks and acoustic characteristics that can be recognized by human listeners. Our work builds on this concept-based perspective by defining a set of acoustically distinctive interpretable concepts and by examining their contribution to predictions in emotion recognition.

\subsection{Our Contribution}
In this paper, we propose a novel concept-based approach for explaining auditory deep learning models using TCAV. We first define a set of semantically meaningful auditory concepts grounded in low-level acoustic characteristics that can be systematically characterized in the audio signal and reliably recognized by human listeners.

We then instantiate these auditory concepts as Concept Activation Vectors within the latent representations of the deep learning models and use TCAV scores to quantify the models' sensitivity to each concept. This enables us to examine, across a collection of samples, which acoustically meaningful concepts are most strongly associated with a given classification outcome. In contrast to explanations based solely on individual input features or spectrogram regions, the proposed approach expresses model behavior in terms of human-interpretable auditory characteristics and as recurrent features across the speech rather than isolated events
and also as the combinations of features rather than just pinpointing one. Consequently, it provides a bridge between the latent decision-making processes of deep neural networks and acoustic attributes that can be recognized and interpreted by human listeners. 

\section{Method}\label{sec:method}

\hide{
Humans can typically detect emotions such as anger or fear in a speaker’s voice with high reliability. Although the underlying cognitive mechanisms are not fully understood or consciously accessible, our subconscious perceptual system rapidly integrates multiple acoustic cues before an explicit categorical judgment (e.g., “anger”) is formed.  

This phenomenon is largely invariant to the individual baseline characteristics of a speaker. For each speaker, with their own idiosyncratic vocal profile, we can still perceive, for example, an increase in loudness, a relative elevation in pitch, and an acceleration in speech rate and articulation compared to that speaker’s typical, emotionally neutral speech.
}

While human perceptual processing remains only partially understood, artificial neural networks are more tractable for systematic analysis. We can formalize a set of intuitive prosodic cues
and quantitatively assess the importance of such elementary speech modifications in the latent decision processes of a neural network.
We employ 
Testing with Concept Activation Vectors 
to estimate the relevance of simple, human-interpretable concepts for a network’s predictions. We select a predefined set of human-interpretable prosodic cues and, by applying gradient-based attribution methods, assign an importance value to each of these auditory concepts. To do so in a principled manner, we employ Shapley values to measure the marginal contribution of each prosodic concept to the network’s output.

\begin{figure*}
    \centering
    \makebox[\linewidth][c]{\includegraphics[width=0.8\linewidth]{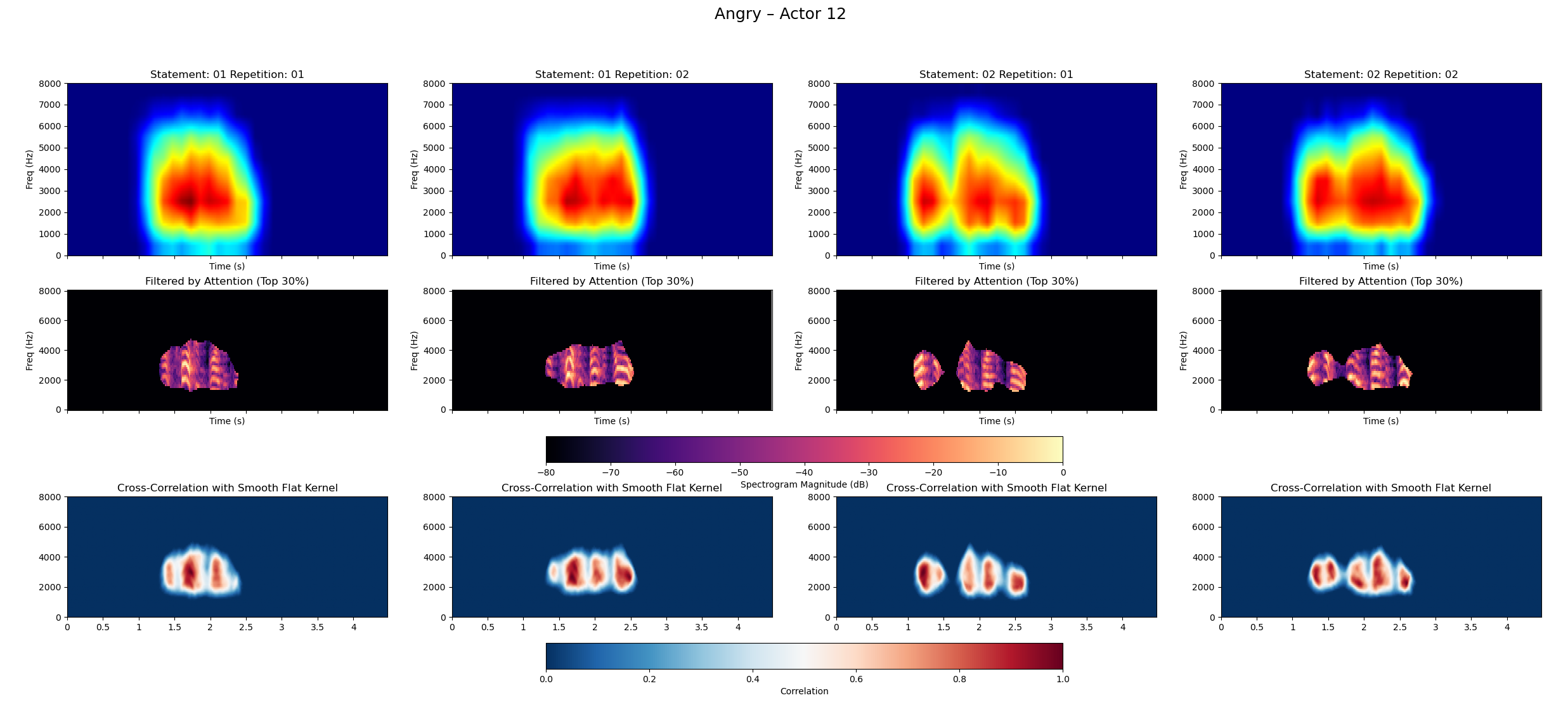}}
    \caption{Grad-Cam, Spectrogram masking and Cross-Correlation for angry recordings of actor 12.}
    \label{fig:grad}
\end{figure*}

Certain emotions are associated with well-defined prosodic patterns across various speakers that are familiar to human listeners; for instance, anger is primarily defined by a short and rapid increase in pitch (as exemplified in figure \ref{fig:grad}).
%
%
Thus apriori acoustic features can be defined and selected. For example, "shouting" (an increased vocal intensity) is associated with more forceful and abrupt closure of the vocal folds, which generates higher-amplitude airflow pulses. In the acoustic spectrum, this substantially modifies the distribution of energy. More formally, the following spectral effects are observed \citep{LU20091253}:
\begin{enumerate}
    \item Flattening of spectral tilt: In soft or conversational speech, the amplitude of higher harmonics decays rapidly with frequency. As vocal intensity increases, higher harmonics are amplified, resulting in a flatter spectral slope (reduced spectral tilt). 
    \item Energy concentration in formant regions: There is a marked increase in acoustic energy in the 1 kHz–4 kHz range. This is particularly important because human auditory sensitivity peaks in this band, which explains why shouting significantly enhances speech intelligibility over distance and in noisy environments.
    \item Increased harmonic richness: Although the fundamental frequency (perceived pitch) may rise slightly due to elevated subglottal pressure, the dominant spectral change is the relative amplification of higher harmonics. The amplitudes of these overtones grow more rapidly than that of the fundamental component.
\end{enumerate}

The above discussion will motivate our feature selection, described immediately below. We also note that an acceleration of normal speech rate tends to convert mild (shallow) prosodic variations into more pronounced (steeper) temporal and spectral changes. More complex vocal phenomena, such as oscillatory variations in voice quality, can be decomposed into more elementary acoustic characteristics. For instance, a given oscillatory pattern can be represented as sequences of increases and decreases in fundamental frequency of which may occur with varying slopes (rapid/steep vs. slow/shallow). 
\hide{By encoding each low-level vocal feature in a multidimensional feature vector, the presence of a characteristic oscillation is reflected in coordinated changes across multiple feature dimensions. In such cases, the corresponding feature components will exhibit larger and mutually consistent deviations relative to other, less relevant features. Consequently, similarity measures such as cosine similarity or dot product between feature vectors become high for signals sharing similar oscillatory patterns.}
Thus, it is not solely the marginal distributions of individual features that matter, but rather their joint configuration in feature space, which allows more complex vocal patterns to be embedded and compared effectively within this vector representation.

To further motivate our approach, we employed Grad-CAM \citep{van2021interpretable}, a gradient-based interpretability technique, to highlight the speech segments that our network considers most relevant for emotion recognition. As illustrated in Figure \ref{fig:grad}, the regions of highest relevance within the spectrogram are predominantly located in transitional segments, where slow or rapid changes are present. This supports the hypothesis that dynamic transitions in acoustic features, rather than static segments alone, play a central role in the model’s emotion discrimination process.

\subsection{The Concepts}\label{ss:concepts}
In our study, the auditory concepts were instantiated as simple geometric patterns in the time--frequency representation. Each concept is defined by a combination of four acoustic properties: 
\textit{long} versus \textit{short};
\textit{constant}, \textit{rising}, or \textit{falling};
\textit{steep} versus \textit{flat};
and
\textit{thick} versus \textit{thin}.
We note that the steep/flat attribute is not applicable to constant contours (only to rising or falling ones). 

The \textit{long} and \textit{short} attributes characterize the temporal extent of a pattern, corresponding to durations below or above 0.1s, respectively. 
The \textit{constant}, \textit{rising}, and \textit{falling} attributes characterize the overall temporal direction of the pattern, with constant implying 0 slope.
The \textit{steep} and \textit{flat} attributes describe the rate of change of the contour, with slopes below or above 1 kHz/s, respectively. 
Finally, the \textit{thick} and \textit{thin} attributes characterize its spectral extent, corresponding to spectral bandwidths below or above 0.1kHz, respectively. 

\begin{figure*}[h]
    \centering
     \makebox[\linewidth][c]{\includegraphics[width=0.8\linewidth]{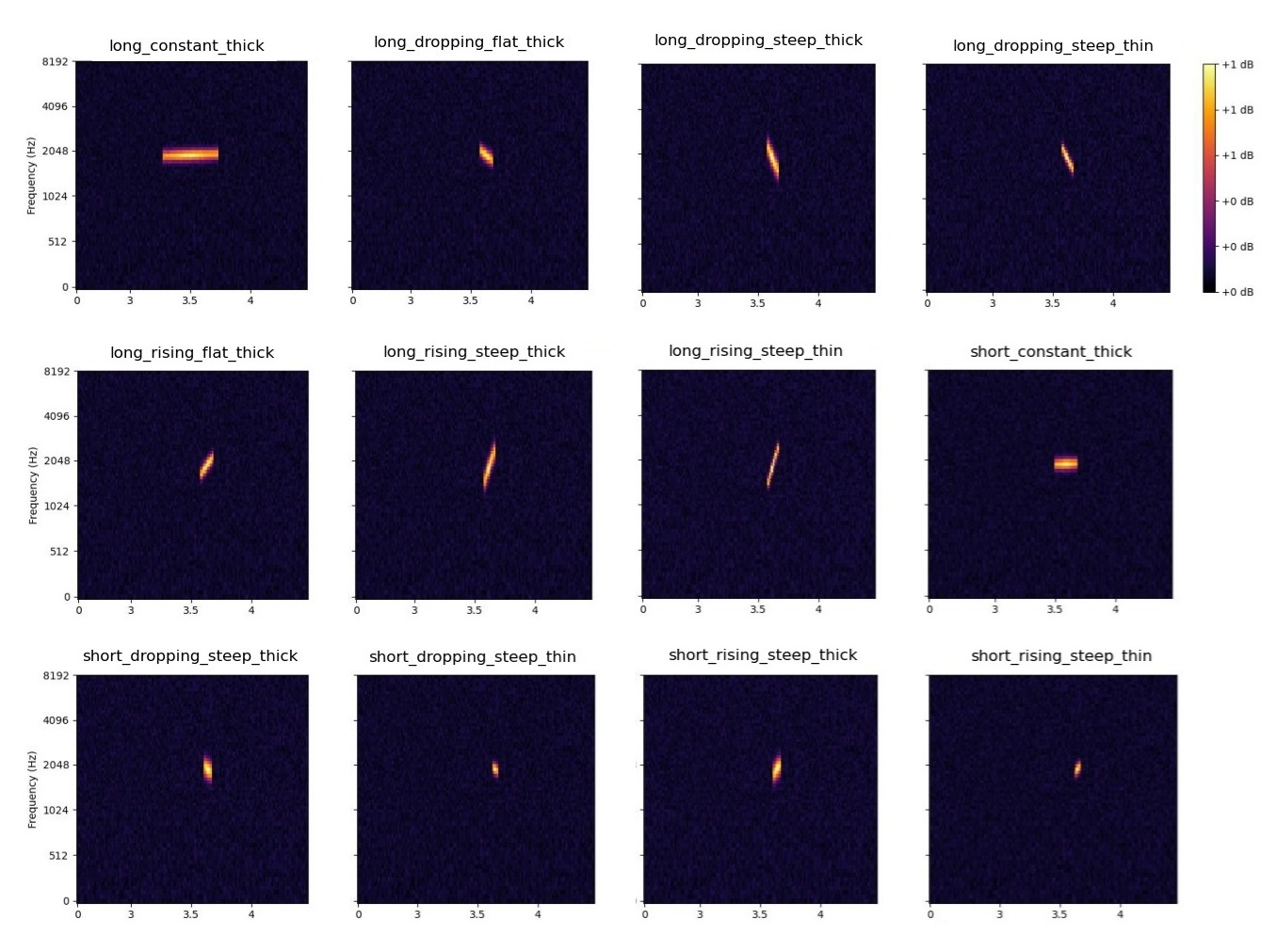}}
    \caption{Example of TCAV concepts on Mel spectrograms.}
    \label{fig:TCA1}
\end{figure*}

These attributes are combined to construct concept classes representing distinct, acoustically interpretable patterns. Figure~\ref{fig:TCA1} illustrates examples of the TCAV concepts represented on Mel-spectrograms. From the set of 20 possible combinations, we selected 12 concept classes that were found to be most relevant to the auditory characteristics investigated in this study (long constant thick, long dropping flat thick, long dropping steep thick, long dropping steep thin, long rising flat thick, long rising steep thick, short constant thick, short dropping steep thick, short dropping steep thin, short rising steep thick, short rising steep thin). Each concept class was subsequently represented by a set of generated examples and used to construct a corresponding CAV for the TCAV analysis.

\section{Experiments}

\subsection{Experimental setup}

\subsubsection{Datasets}
\label{subsec:datasets}

The experimental evaluation was conducted on three publicly available speech emotion recognition datasets as described in Table~\ref{tab:datasets}. The primary one used for the entire experimental pipeline,
including model training
and TCAV analysis, was the RAVDESS dataset \citep{livingstone2018ravdess}.
RAVDESS consists of 1,440 clean English speech recordings with balanced male and
female speakers and eight emotion classes: \emph{angry, calm, disgust, fearful,
happy, neutral, sad}, and \emph{surprised}. Its controlled recording conditions and
balanced class structure make it well suited for explainability analysis.

To evaluate the robustness and generalization of the concept-based explainability
method for emotion detection, two additional datasets were used for benchmarking. 
The TESS dataset \citep{dimitriadis2014tess} contains 2,800 English utterances spoken by two female speakers
across seven emotion classes, while the CREMA-D dataset \citep{cao2014cremad} contains 7,442 samples
spoken by both male and female actors with six emotion classes. Although TESS
exhibits low acoustic variability and CREMA-D suffers from class imbalance, both
datasets provide complementary evaluation settings for testing the stability of
TCAV-based explanations across different data distributions. 

\begin{table}[H]
\centering
\begin{tabular}{|l|p{1cm}|p{1cm}|p{2.5cm}|}
\hline
\textbf{Dataset} & \textbf{Samples} & \textbf{Gender} & \textbf{Emotions}   \\ \hline
 RAVDESS & 1440 & M \& F & Angry, Calm, Disgusted, Fearful, Happy, Neutral, Sad, Surprised  \\ \hline
 CREMA-D & 7442 & M \& F & Angry, Disgusted, Fearful, Happy, Neutral, Sad \\ \hline
 TESS & 2800 & F only & Angry, Disgusted, Fearful, Happy, Neutral, Sad, Surprised \\ \hline
\end{tabular}
\caption{Summary of speech emotion recognition datasets considered. RAVDESS was the chosen dataset for a full training, Grad-Cam and TCAV pipeline. CREMA-D and TESS were chosen for only TCAV benchmarking, which required training separate models for them.}
\label{tab:datasets}
\end{table}

\subsubsection{Data Processing and Models}
\label{subsec:models}

The emotion recognition experiments were based on a convolutional neural network adapted from the
EmoNet architecture \citep{gerczuk2021emonet} which to the authors claim receives high score in 
emotion detection task on various datasets. The model receives the mel-spectrogram representations as input
and employs residual convolutional blocks with attention mechanisms for emotion
classification. Spectrograms were generated using a sampling rate of 16 kHz, FFT
size of 512, hop length of 256 samples, and 64 mel frequency bins, with inputs
padded or truncated to a maximum duration of 4.5 seconds.




\subsubsection{TCAV model}

As explained in Section~\ref{ss:concepts}, there are 12 concepts constructed from possible combinations of four properties: 
long vs.\ short;
constant, rising, or falling;
thick vs.\ thin;
and
steep vs.\ flat. 
To train the TCAV model, we generated 100 synthetic instances of each concept, positioning them at varying time–frequency locations. This procedure enabled the model to learn to identify, for example, long, thin, and steep variations in the speaker’s pitch. The trained TCAV model was then applied 
in order to extract the importance vector associated with each concept for the model.
We subsequently analyzed the importance vectors to determine whether the extracted concepts correlate with the institutional framework described in Section \ref{sec:method}, to assess how these emotion-related concepts may be perceived by human listeners, and to evaluate the extent to which the resulting vectors for different emotions are consistent across different neural network architectures and datasets.

We further investigated whether centroid-based clustering of these vectors could support downstream classification tasks, including emotion recognition and speaker identification, by leveraging the presence, absence, or relative importance of the identified distinctive features.

In addition, we applied unsupervised clustering to estimate the optimal number of clusters using the silhouette coefficient, with the objective of assessing whether emotions form separable and internally coherent groups and identifying which emotion categories exhibit the greatest distinctiveness.

We then employed dimensionality reduction methods to visually examine whether the importance vectors exhibit natural grouping consistent with their corresponding emotion labels.

Finally, we quantified concept importance and relevance via insertion and deletion evaluations, in order to demonstrate that the hypothesis-driven concepts are critical contributors to the neural network’s latent decision-making process.

\subsection{Emotion Detection Results}

 

We first trained a base model using our EmoNet-based emotion classifier on the RAVDESS dataset. The dataset was split into training, validation, and test sets at an 80/10/10 ratio, using a speaker-independent approach so that validation and testing occur on unseen voices. The split was performed by actor ID rather than by randomizing individual files, ensuring each actor's audio appears in only one subset and preventing data leakage. Our model achieved 
 86$\%$ accuracy on the RAVDESS dataset.

TCAV was then integrated by attaching the concept classifier to the last convolutional layer of this network. The resulting TCAV-augmented model produces, for each input instance, a magnitude score for every concept, yielding a concept-activation vector per sample.

\paragraph{Emotion explainability.} Table~\ref{tab:concept-magnitude-ravdess-transposed} reveals several consistent patterns in how spectrogram concepts relate to specific emotions. \textit{Fearful} exhibits uniformly negative magnitudes across all twelve concepts, with particularly strong negative associations for \textit{long rising steep thin} ($-2.262$) and \textit{short rising steep thick} ($-2.641$), suggesting that fearful speech is characterized by the general absence of these frequency-modulation patterns.
In contrast, \textit{surprised} and \textit{disgusted} show consistently positive magnitudes across nearly all concepts, indicating that these emotions are actively defined by the presence of pronounced pitch and intensity fluctuations. \textit{Calm} shows the opposite trend, with predominantly negative values, aligning with its expected low-energy, low-variation acoustic profile. Notably, \textit{happy} and \textit{neutral} display magnitudes clustered close to zero across most concepts, with no single concept showing a strong positive or negative association. This lack of a distinctive concept signature is consistent with the substantial overlap between these two emotions observed in the PCA and clustering analyses (Figure~\ref{fig:TCAV-PCA-ALL-RAVDESS}), and further supports our finding that neutral, calm, and happy are concept-adjacent rather than concept-distinct in the learned representation space.
\begin{table*}[h]
\centering
\caption{Average Magnitude of Concepts Per Label (RAVDESS)}
\label{tab:concept-magnitude-ravdess-transposed}
\begin{tabular}{lcccccccc}
\hline
\textbf{Concept} & \textbf{angry} & \textbf{calm} & \textbf{disgusted} & \textbf{fearful} & \textbf{happy} & \textbf{neutral} & \textbf{sad} & \textbf{surprised} \\
\hline
long constant thick        &  0.304 & -0.390 &  1.242 & -1.441 & -0.018 & -0.331 & -1.032 &  1.885 \\
long dropping flat thick   &  1.734 & -1.827 &  1.214 & -1.656 & -0.572 & -0.933 & -0.303 &  0.954 \\
long dropping steep thick  & -0.517 & -0.346 &  0.647 & -1.628 & -0.081 & -0.039 & -0.473 &  1.228 \\
long dropping steep thin   &  1.329 & -1.043 &  1.518 & -1.857 & -0.318 & -0.823 & -0.455 &  1.320 \\
long rising flat thick     & -0.912 & -0.145 &  0.761 & -1.072 &  0.348 &  0.388 & -0.977 &  1.447 \\
long rising steep thick    &  1.226 & -1.052 &  1.395 & -1.752 & -0.124 & -0.761 & -0.351 &  1.334 \\
long rising steep thin     & -0.748 & -0.490 &  1.093 & -2.262 &  0.340 & -0.200 & -0.720 &  1.492 \\
short constant thick       &  0.824 & -0.203 &  0.870 & -1.342 & -0.099 & -0.514 &  0.441 &  0.587 \\
short dropping steep thick & -0.257 & -0.262 &  0.587 & -1.423 &  0.057 & -0.219 & -0.145 &  0.601 \\
short dropping steep thin  &  1.132 & -0.844 &  0.570 & -1.046 & -0.388 & -0.839 & -0.142 &  0.619 \\
short rising steep thick   & -0.138 & -0.622 &  1.398 & -2.641 &  0.194 & -0.200 & -0.671 &  1.808 \\
short rising steep thin    & -0.808 &  0.489 &  0.760 & -2.088 &  0.382 &  0.141 & -0.012 &  0.916 \\
\hline
\end{tabular}%
\end{table*}

To assess whether emotions naturally cluster according to their original labels, we applied 
k-means clustering to these concept-activation vectors, with 
$k=8$ corresponding to the eight annotated emotions of the RAVDESS dataset. Each sample was assigned to a cluster according to its nearest centroid in the feature space. Fixing 
$k$ to the number of ground-truth classes serves a specific diagnostic purpose: it allows a direct, interpretable one-to-one comparison between predicted clusters and true labels, functioning as a supervised alignment check rather than an open-ended search for structure.

Table~\ref{tab:rad} presents the results of the 
$k=8$ diagnostic clustering. Most emotions can be clearly distinguished across utterances and speakers, suggesting they exhibit human-understandable acoustic features that allow reliable identification. However, the clusters associated with "happy" and "neutral" are distributed relatively uniformly throughout the feature space (and neutral and calm appear closely related). This is partly expected for neutral utterances, which by definition lack salient expressive features and vary substantially across speakers and sentences. The absence of a clear, compact cluster for "happy" is more surprising, however, as it suggests this emotion does not manifest through a consistent set of distinctive acoustic cues in this dataset.


\begin{table*}[h]
\centering
\caption{Label distribution on centroid-per-label clustering Ravdess}
\begin{tabular}{lcccccccc}
\toprule
\textbf{true\_label} & \textbf{angry clus} & \textbf{calm clus} & \textbf{disgust clus} & \textbf{fearful clus} & \textbf{happy clus} & \textbf{neutral clus} & \textbf{sad clus} & \textbf{surprised clus} \\
\midrule
angry      & \textbf{0.973} & 0.000 & 0.005 & 0.021 & 0.000 & 0.000 & 0.000 & 0.000 \\
calm       & 0.000 & \textbf{0.836} & 0.016 & 0.038 & 0.049 & 0.005 & 0.005 & 0.049 \\
disgusted    & 0.006 & 0.000 & \textbf{0.889} & 0.000 & 0.006 & 0.000 & 0.000 & 0.100 \\
fearful    & 0.000 & 0.000 & 0.000 & \textbf{1.000} & 0.000 & 0.000 & 0.000 & 0.000 \\
happy      & 0.023 & 0.273 & 0.102 & 0.057 & \textbf{0.188} & 0.114 & 0.006 & 0.239 \\
neutral    & 0.000 & \textbf{0.202} & 0.036 & 0.095 & 0.107 & \textbf{0.381} & 0.012 & 0.167 \\
sad        & 0.135 & 0.064 & 0.111 & 0.193 & 0.000 & 0.000 & \textbf{0.497} & 0.000 \\
surprised  & 0.000 & 0.000 & 0.147 & 0.000 & 0.011 & 0.006 & 0.000 & \textbf{0.836} \\
\bottomrule
\end{tabular}
\label{tab:rad}
\end{table*}

\begin{figure}
\centering
\includegraphics[width=0.95\linewidth]{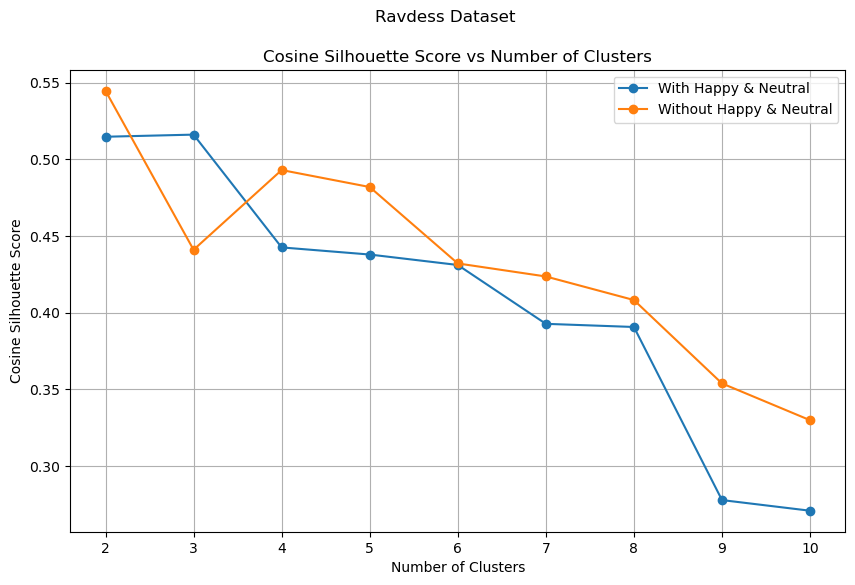}
\caption{Cosine silhouette score per number of clusters (RAVDESS)}
\label{fig:clustersNumber}
\end{figure}

In a separate unsupervised search over 
$k$, the number of clusters that best fit the data was 5, since the separation scores peak around 
$k=4-5$, as shown in Figure~\ref{fig:clustersNumber}.
This lower optimal  $k$ is consistent with the diagnostic result above: emotions such as neutral, calm, and happy overlap substantially in the concept space, so the acoustic concept space does not naturally decompose into as many separable clusters as there are labeled emotions — some emotions are concept-adjacent rather than concept-distinct.

To further investigate these high-dimensional concept representations and provide an interpretable visualization, we applied Principal Component Analysis (PCA) to project the 12-dimensional concept space into two dimensions where the separation ability of the different classes may be apparent at a glance.
We examined how samples and their associated emotion classes were distributed and clustered in a two-dimensional space under various clustering configurations.
%
%
%
%
%

\hide{
\begin{figure*}[h]
\centering
\begin{subfigure}{.5\linewidth}
  \centering
  \includegraphics[width=.9\linewidth]{pca_all_cavs n_test_ravdess.png}
\end{subfigure}%
\begin{subfigure}{.5\linewidth}
  \centering
  \includegraphics[width=.9\linewidth]{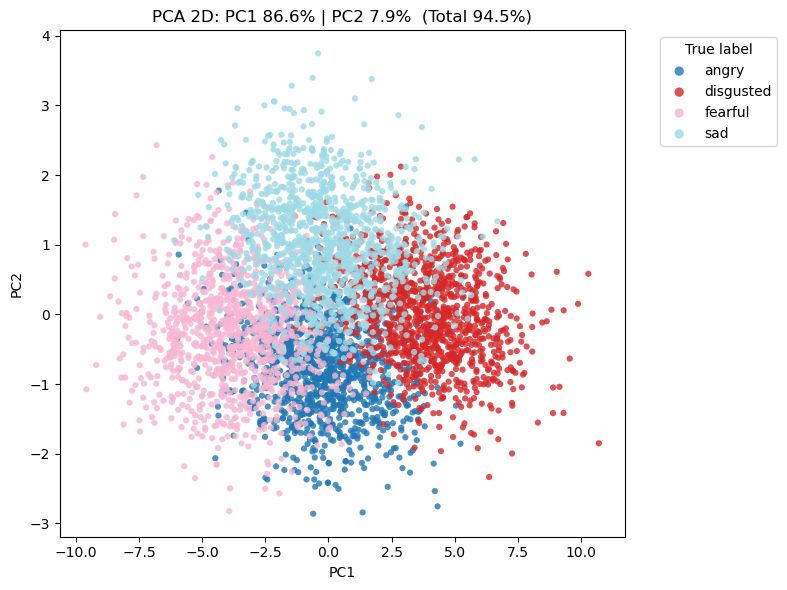}
\end{subfigure}
\caption{Left: PCA visualization of all concepts vectors reduced to 2D Space (RAVDESS). Right: Visualization with with happy and neutral removed}
\label{fig:TCAV-PCA-ALL-RAVDESS}
\end{figure*}
}

\begin{figure*}
    \centering
    \includegraphics[width=\linewidth]{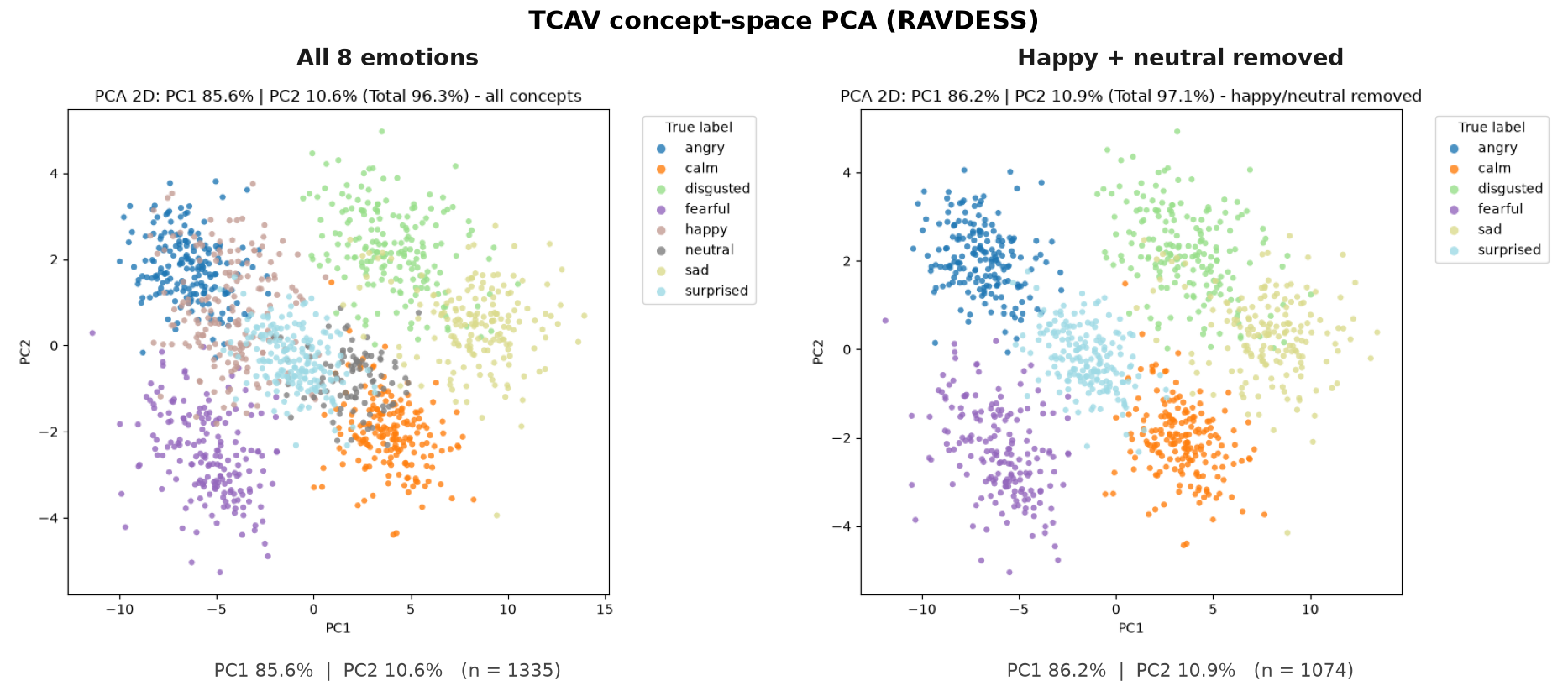}
     \caption{Left: PCA visualization of all concepts vectors reduced to 2D Space (RAVDESS). Right: Visualization with happy and neutral removed}
    \label{fig:TCAV-PCA-ALL-RAVDESS}
\end{figure*}



As illustrated, when all emotions are included (Figure \ref{fig:TCAV-PCA-ALL-RAVDESS} Left), the PCA projection reveals that most emotions form relatively well-separated groups, whereas happy and neutral samples are dispersed across the feature space. When happy and neutral are removed (Figure \ref{fig:TCAV-PCA-ALL-RAVDESS} Right), the remaining emotions form approximately five well-defined clusters. 
These findings may suggest that speakers exhibit greater consistency, and are therefore more easily classifiable, when expressing negative emotions than when expressing positive ones. Informally, most individuals can reliably produce utterances that convey sadness or anger, whereas the production of vocal expressions that are unambiguously associated with happiness, and that can be clearly distinguished from, for example, surprise or a mere increases in vocal intensity, appears to be more difficult.

This pattern is also reflected in the design of most emotional speech corpora, in which negative emotions are typically represented by multiple, finely grained differentiated categories, whereas positive emotions often captured by only one or two categories.


\paragraph{The TESS and CREMA-D results.} To validate our findings, we applied the same methodology also to the TESS and CREMA-D  datasets as well. 
The model was fine-tuned via transfer learning by retraining only the final fully connected layer to adapt the classifier to the differing label sets across the datasets.

The TESS dataset yields comparable findings. The model trained on RAVDESS does not generalize as effectively to TESS, achieving only 70\% overall accuracy. However, the TCAV analysis was restricted to samples with high classification confidence (greater than 90).  

\begin{figure*}[h]
    \centering
    \begin{subfigure}[b]{0.5\textwidth}
        \includegraphics[width=\textwidth]{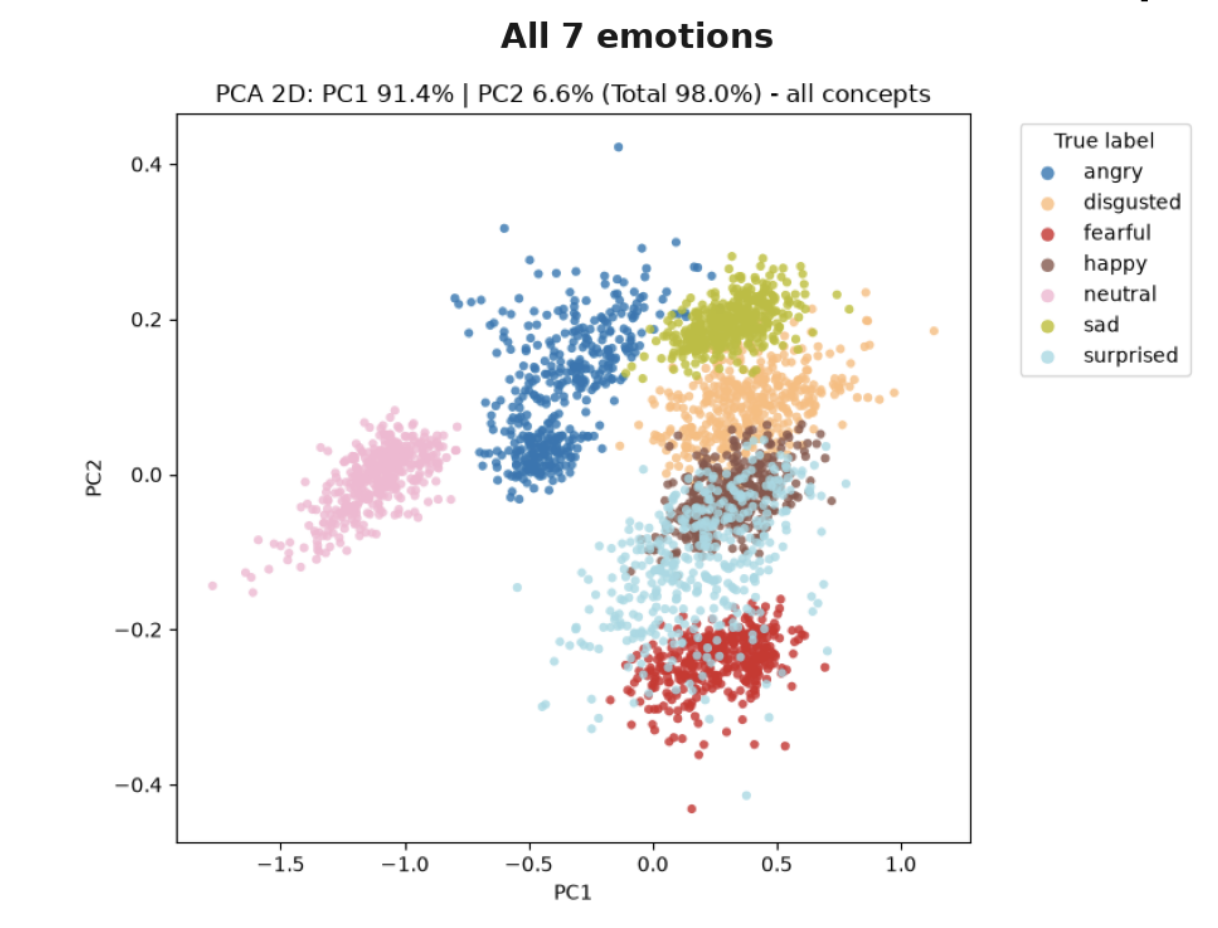}
    \end{subfigure}
    \hfill
    \begin{subfigure}[b]{0.47\textwidth}
        \includegraphics[width=\textwidth]{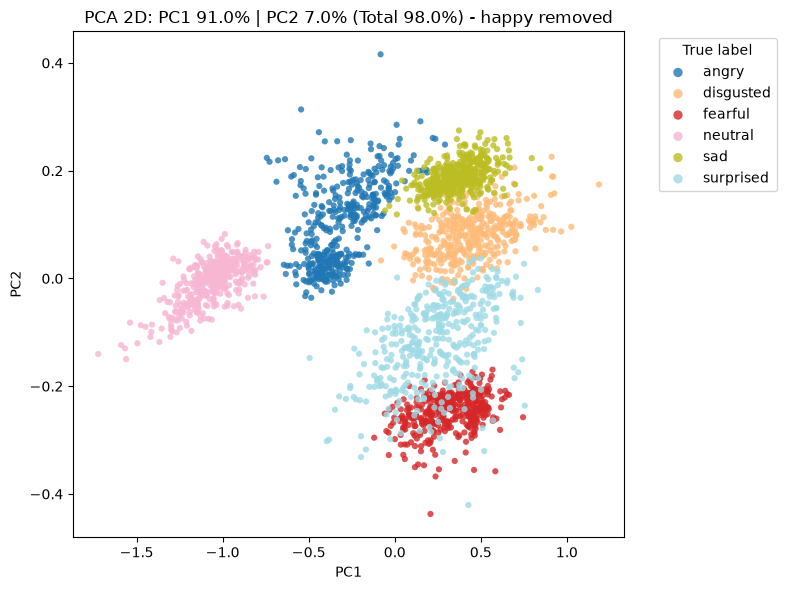}
    \end{subfigure}
    \caption{Left: PCA visualization of all concepts vectors reduced to 2D Space (TESS). Right: Visualization with happy removed.}
    \label{fig:TCAV-PCA-ALL-TESS-NO-HAPPY-NEUTRAL}

\end{figure*}

The results for the TESS dataset PCA projections, shown in Figure \ref{fig:TCAV-PCA-ALL-TESS-NO-HAPPY-NEUTRAL}, again reveal that the happy class strongly overlaps other emotions and broadly dispersed across the feature space.
Further reinforcing our previous claim regarding the lack of the ability of humans to express distinctive features in positive emotions.
There is no "calm" in this dataset and so neutral emotion in this dataset are very distinct and cluster easily since unlike other emotions they have low correlations with any of the concepts or prosodic cues.

A further, readily apparent inference from inspection of the PCA projection is that participants in the TESS dataset occasionally conflated fearful and surprised expressions, a pattern that is plausibly attributable to the perceptual similarity between these affective categories.
This was true to some extent to between angry and sad.





Table \ref{tab:tess} further corroborates this conclusion. It reports the classification outcomes obtained via unsupervised clustering with seven clusters. The results indicate that the emotions disgust, neutral, sad and fearful were assigned to distinct clusters with high confidence, whereas angry, surprised and happy were not reliably separated.


\begin{table*}[ht]
\centering
\caption{true label distribution on centroid-per-label clustering - Tess} 
\begin{tabular}{lccccccc}
\toprule
\textbf{true\_label} & \textbf{angry clus} & \textbf{disgusted clus} & \textbf{fearful clus} & \textbf{happy clus} & \textbf{neutral clus} & \textbf{sad clus} & \textbf{surprised clus} \\
\midrule
angry      & \textbf{0.353} & 0.115 & 0.000 & 0.010 & 0.180 & \textbf{0.288} & 0.055 \\
disgusted  & 0.020 & \textbf{0.895} & 0.000 & 0.000 & 0.003 & 0.023 & 0.060 \\
fearful    & 0.000 & 0.000 & \textbf{0.885} & 0.050 & 0.000 & 0.065 & 0.000 \\
happy      & 0.005 & 0.013 & 0.228 & 0.193 & \textbf{0.410} & 0.128 & 0.025 \\
neutral    & 0.003 & 0.000 & 0.000 & 0.005 & \textbf{0.992} & 0.000 & 0.000 \\
sad        & 0.000 & 0.000 & 0.000 & 0.000 & 0.000 & \textbf{1.000} & 0.000 \\
surprised  & 0.068 & 0.101 & 0.046 & 0.114 & \textbf{0.253} & \textbf{0.243} & 0.175 \\
\bottomrule
\end{tabular}
\label{tab:tess}
\end{table*}

The results for the CREMA-D dataset reaffirm that our predefined set of patterns is apparent in the classification process for each emotion, using the same predominant features as observed in the other datasets.

\begin{figure*}[h]
    \centering
    \includegraphics[width=0.4\linewidth]{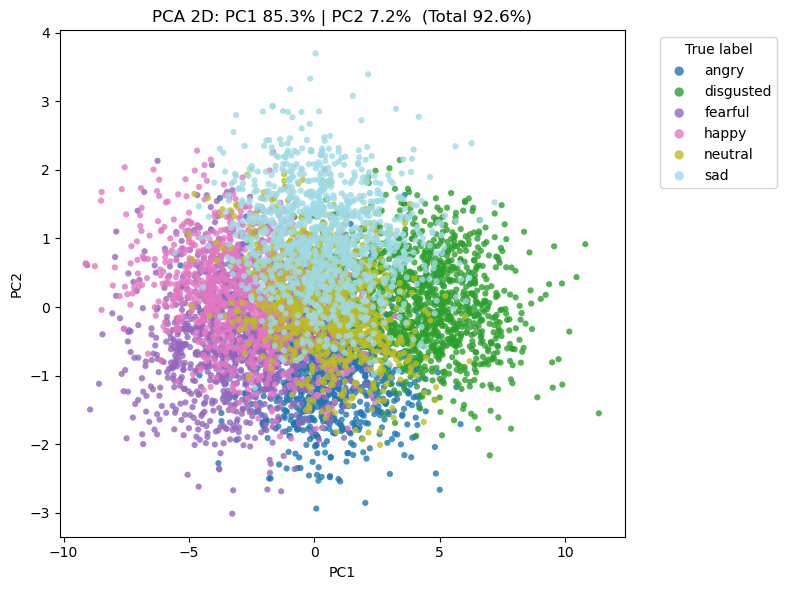}
    \includegraphics[width=0.4\linewidth]{pca_all_cavs_without_happy_and_neutral.png}
    \caption{PCA visualization of all concepts vectors reduced to 2D Space with happy and neutral removed (Crema-D)}
    \label{fig:TCAV-PCA-ALL-CREMAD-NO-HAPPY-NEUTRAL}
\end{figure*}

In this case, however, the angry class is also broadly distributed and exhibits substantial overlap and shared feature characteristics with the disgust class (see Figure \ref{fig:TCAV-PCA-ALL-CREMAD-NO-HAPPY-NEUTRAL}).  
The two-dimensional PCA projection reveals four distinct centroids (after removing the happy and neutral classes), although the decision region associated with the angry class remains highly dispersed.



\begin{table*}[ht]
\centering
\caption{true label distribution on centroid-per-label clustering - Crema-D}
\begin{tabular}{lcccccc}
\toprule
\textbf{true\_label} & \textbf{angry clus} & \textbf{disgust clus} & \textbf{fearful clus} & \textbf{happy clus} & \textbf{neutral clus} & \textbf{sad clus} \\
\midrule
angry     & \textbf{0.440} & \textbf{0.308} & 0.224 & 0.003 & 0.017 & 0.008 \\
disgust & 0.002 & \textbf{0.979} & 0.001 & 0.000 & 0.001 & 0.018 \\
fearful   & 0.070 & 0.031 & \textbf{0.825} & 0.046 & 0.014 & 0.014 \\
happy     & 0.021 & 0.041 & 0.223 & \textbf{0.622} & 0.067 & 0.026 \\
neutral   & 0.076 & \textbf{0.314} & 0.137 & 0.081 & \textbf{0.334} & 0.058 \\
sad       & 0.010 & \textbf{0.354} & 0.094 & 0.116 & 0.013 & \textbf{0.413} \\
\bottomrule
\end{tabular}
\end{table*}

\subsection{Concept Importance via Insertion and Deletion}
\label{sec:concept-ablation}

TCAV assigns each concept a sensitivity score, but a score alone is not evidence that the model \emph{uses} the concept. Insertion and deletion~\citep{petsiuk2018rise} supplies that evidence: an explanation is faithful if removing what it deems important degrades the prediction quickly, and if restoring it to an uninformative baseline recovers the prediction quickly. We adapt this protocol from input regions to concept directions.

\subsubsection{Method}
\label{sec:ablation-method}

Let $a \in \mathbb{R}^{D}$ be the activation of a sample at the layer in which
the Concept Activation Vectors (CAVs) were fitted, and let $c$ be the class the
model predicts for that sample. Because the $K=12$ raw CAVs are fit
independently, they are generally correlated and their directions overlap;
subtracting them one at a time would therefore remove a shared component more
than once. To avoid this, we orthonormalize the CAVs into an arbitrary orthonormal unit basis
$q_1,\dots,q_K$, and the projection of $a$ onto the concept
subspace decomposes into independent, non-overlapping per-concept components
$(a \cdot q_i)\, q_i$.

Given a ranking of the concepts by importance, deletion and insertion at step
$k$ are defined as
\begin{align}
a^{\text{del}}_k &= a - \textstyle\sum_{i \in \mathcal{S}_k} (a \cdot q_i)\, q_i,\\
a^{\text{ins}}_k &= a - \textstyle\sum_{i=1}^{K} (a \cdot q_i)\, q_i
                     + \textstyle\sum_{i \in \mathcal{S}_k} (a \cdot q_i)\, q_i,
\end{align}
where $\mathcal{S}_k$ holds the $k$ highest-ranked concepts. Deletion starts
from the full activation $a$ and progressively subtracts the components of
the top-$k$ concepts, testing how quickly the prediction degrades as
important concept information is removed. Insertion does the reverse: the
first two terms strip out the \emph{entire} concept subspace, leaving an
uninformative baseline activation, and the third term restores only the
top-$k$ concepts' components, testing how quickly the prediction recovers as
important information is added back. By construction
$a^{\text{del}}_0 = a^{\text{ins}}_K = a$ - deletion begins and insertion
ends at the unmodified activation,  so the two curves are complementary,
approaching the same point from opposite directions. The modified activation
is propagated through the remainder of the network, and we record the
model's confidence in class $c$ at each step.

\paragraph{Confidence measure.}
We report the \emph{logit margin} (the logit of class $c$ minus the largest
competing logit) rather than the softmax probability. The classifier is
highly confident on its own predictions, with a mean predicted probability of
$0.99$, so its softmax outputs are saturated: probability-based curves stay
flat to four decimal places no matter how strong the intervention is. The
logit margin measures the same underlying quantity but, unlike the
probability, is not compressed by the softmax's saturation, so it remains
sensitive enough to reveal differences between interventions.

\paragraph{Controls.}
Two controls separate two distinct claims. The \textsc{random} control applies
the identical procedure to the same concept subspace in shuffled order, testing
whether the \emph{ranking} carries information. The \textsc{noise} control
replaces the CAVs with $K$ random orthonormal directions, testing whether the
\emph{subspace} carries information or whether any $K$-dimensional subspace
would behave the same. All experiments use the $1{,}335$ correctly classified
RAVDESS recordings.

\subsubsection{Faithfulness of the TCAV ranking}
\label{sec:ablation-faithfulness}

Table~\ref{tab:ablation-auc} reports the area under the deletion and insertion
curves. A faithful ranking yields a low deletion AUC and a high insertion AUC.

\begin{table*}[t]
\centering
\caption{Insertion--deletion areas under the curve, and the total confidence
lost when all $K=12$ directions are removed. Lower deletion AUC and higher
insertion AUC indicate a more faithful ranking.}
\label{tab:ablation-auc}
\begin{tabular}{lccc}
\toprule
Ordering & Deletion AUC $\downarrow$ & Insertion AUC $\uparrow$ & Total drop \\
\midrule
TCAV importance      & 8.82 & 8.67 & $-0.769$ \\
Shuffled (control)   & 8.75 & 8.75 & $-0.769$ \\
Random subspace (noise) & 9.09 & 9.09 & $-0.002$ \\
\bottomrule
\end{tabular}
\end{table*}

Two conclusions follow, and they point in opposite directions.
\begin{enumerate}
    \item 
The concepts are informative \emph{as a set}. Deleting the $12$ concept
directions costs $0.769$ of margin, whereas deleting $12$ random directions
costs $0.002$, a factor of roughly $380$. Since both interventions remove
exactly $12$ of $D=71{,}680$ dimensions, the difference is attributable
entirely to \emph{which} subspace is removed: the CAVs are aligned with
class-relevant structure rather than with arbitrary directions.

\item The TCAV ranking, however, is not faithful. Ordering deletions by TCAV
importance (AUC $8.82$) is no better than shuffling them (AUC $8.75$), and both
necessarily converge to the same endpoint because they remove the same subspace.
Were the per-sample importance scores meaningful, removing the highest-ranked
concepts first would degrade the prediction faster than removing them in
arbitrary order.

This is consistent with the geometry of the CAVs themselves: fitted pairwise
against a random counterexample set, the twelve directions have a mean pairwise
cosine similarity of $0.995$, so they span approximately one effective
dimension. A ranking cannot recover per-concept structure that the
representation does not contain.
\end{enumerate}
\subsubsection{Magnitude of the effect}
\label{sec:ablation-percent}

\begin{figure*}[t]
\centering
\includegraphics[width=\linewidth]{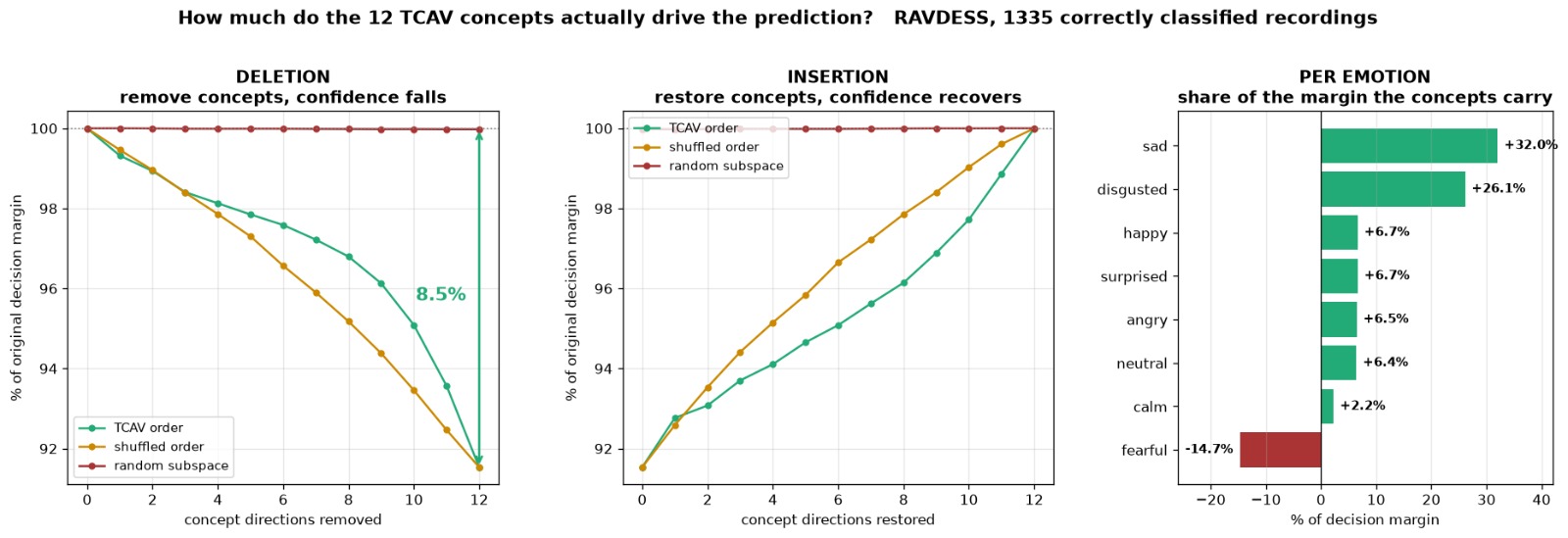}
\caption{Insertion and deletion expressed as a percentage of the original
decision margin. Left: deleting concept directions, most important first.
Centre: restoring them to a stripped activation. Right: the share of the margin
carried by the concepts, per emotion. Negative values indicate emotions whose
confidence \emph{increases} when the concepts are removed.}
\label{fig:percent-impact}
\end{figure*}

The areas in Table~\ref{tab:ablation-auc} are in logit units, which are hard to
interpret on their own. Normalising every curve by the untouched decision margin
expresses the same result as a percentage of the model's confidence
(Figure~\ref{fig:percent-impact}).
Removing all twelve concept directions costs $8.5\%$ of the decision margin;
removing twelve random directions costs $0.02\%$. The concepts are therefore
roughly $380$ times more consequential than an arbitrary subspace of the same
dimension, while still accounting for under a tenth of the evidence the model
uses. This is the quantitative form of the qualified conclusion above: the
concept vocabulary is real but partial, and the remaining $91.5\%$ of the margin
rests on structure the twelve hand-designed patterns do not describe.

\begin{table}[t]
\centering
\caption{Share of the decision margin carried by the twelve concepts, per
emotion (ratio of means; $n$ is the number of correctly classified recordings).
A negative value means the concepts collectively argue \emph{against} the
predicted class.}
\label{tab:percent-emotion}
\begin{tabular}{lrrrr}
\toprule
Emotion & $n$ & Baseline & After removal & \% of margin \\
\midrule
sad       & 168 & 8.44 & 5.74 & $+32.0$ \\
disgusted & 182 & 9.09 & 6.72 & $+26.1$ \\
happy     & 169 & 9.14 & 8.54 & $+6.7$ \\
surprised & 180 & 8.67 & 8.09 & $+6.7$ \\
angry     & 182 & 8.57 & 8.01 & $+6.5$ \\
neutral   &  92 & 9.14 & 8.55 & $+6.4$ \\
calm      & 184 & 9.69 & 9.47 & $+2.3$ \\
fearful   & 178 & 9.94 & 11.41 & $-14.7$ \\
\midrule
overall   & 1335 & 9.09 & 8.32 & $+8.5$ \\
\bottomrule
\end{tabular}
\end{table}

The per-emotion split in Table~\ref{tab:percent-emotion} is markedly uneven. The
concepts carry a third of the margin for \emph{sad} and a quarter for
\emph{disgusted}, but only a few percent for \emph{calm}, \emph{angry},
\emph{neutral}, \emph{happy} and \emph{surprised}. For \emph{fearful} the effect
is negative: removing the concepts \emph{raises} the margin by $14.7\%$, so on
balance the modelled patterns are evidence against that class rather than for
it. The vocabulary is thus most explanatory for the sustained, low-arousal
classes and least explanatory---indeed counter-explanatory---for \emph{fearful}.

The ablation study supports a qualified conclusion. The concept set is
meaningful: the subspace it spans is strongly class-relevant relative to a
random subspace of equal dimension, and leave-one-out deletion identifies a
clear, acoustically interpretable ordering dominated by sustained harmonic
energy. The per-emotion decomposition further recovers signed,
emotion-specific roles that are consistent with the phonetic character of the
classes.

\section{ Conclusion and Discussion}

In this work we introduced artificial simple and comprehendible concepts corresponding to vocal patterns which are human-interpretable, both audibly and visually. We then trained a model to recognize these concepts. The successful execution of this pattern-learning model allowed us to compute the significance of each of these concepts within the decision process of a neuralnet  model. This in turn allowed us to explain the significance of each concept for the final decision of the model. This both provides us with a deeper understanding of the model, as well as suggests directions for model improvement, the creation of generative models and both the detection and execution of adversarial attacks. 

\bibliographystyle{cas-model2-names}

\bibliography{references}

@inproceedings{kumar2021Interspeach,
  author       = {Puneet Kumar and
                  Vishesh Kaushik and
                  Balasubramanian Raman},
  editor       = {Hynek Hermansky and
                  Honza Cernock{\'{y}} and
                  Luk{\'{a}}s Burget and
                  Lori Lamel and
                  Odette Scharenborg and
                  Petr Motl{\'{\i}}cek},
  title        = {Towards the Explainability of Multimodal Speech Emotion Recognition},
  booktitle    = {22nd Annual Conference of the International Speech Communication Association,
                  Interspeech 2021, Brno, Czechia, August 30 - September 3, 2021},
  pages        = {1748--1752},
  publisher    = {{ISCA}},
  year         = {2021},
  url          = {https://doi.org/10.21437/Interspeech.2021-1718},
  doi          = {10.21437/INTERSPEECH.2021-1718}
}

@article{XAAIreview:2026,
  author    = {Ebraheem, M. and Toghranegar, J. and Bensoussan, Y. and Templeton, J. M.},
  title     = {Explainable and Interpretable {AI} for Voice and Speech Analysis in Clinical Care: A Systematic Review},
  journal   = {Journal of Medical Internet Research},
  year      = {2026},
  month     = {April},
  doi       = {10.2196/83790},
  note      = {Published online April 20, 2026}
}

@inproceedings{Kang2025AudioGenX,
  author    = {Kang, H. and Han, G. and Jeong, Y. and Park, H.},
  title     = {AudioGenX: Explainability on Text-to-Audio Generative Models},
  booktitle = {Proceedings of the AAAI Conference on Artificial Intelligence},
  volume    = {39},
  number    = {17},
  pages     = {17733--17741},
  year      = {2025},
  doi       = {10.1609/aaai.v39i17.33950}
}

@article{ALABI2026,
title = {A comprehensive investigation of auditory-induced emotions combining psychoacoustic metrics, facial emotion recognition, and explainable deep learning},
journal = {Expert Systems with Applications},
volume = {322},
pages = {132385},
year = {2026},
issn = {0957-4174},
doi = {https://doi.org/10.1016/j.eswa.2026.132385},
url = {https://www.sciencedirect.com/science/article/pii/S0957417426012984},
author = {Abeeb Opeyemi Alabi and Byoung-Gyu Song and Namcheol Kang}
}

@ARTICLE{Trust:2025,
  author={Chakrabarty, Sudip and Bishwas, Pappu and Bandyopadhyay, Mainak and Sublime, Jérémie},
  journal={IEEE Access}, 
  title={Can We Trust AI With Our Ears? A Cross-Domain Comparative Analysis of Explainability in Audio Intelligence}, 
  year={2025},
  volume={13},
  number={},
  pages={179733-179758},
    doi={10.1109/ACCESS.2025.3622161}}

@article{
XAAIreview:2024,
author = {Alican Akman  and Björn W. Schuller },
title = {Audio Explainable Artificial Intelligence: A Review},
journal = {Intelligent Computing},
volume = {3},
number = {},
pages = {0074},
year = {2024},
doi = {10.34133/icomputing.0074},
URL = {https://spj.science.org/doi/abs/10.34133/icomputing.0074},
eprint = {https://spj.science.org/doi/pdf/10.34133/icomputing.0074} }

@inproceedings{Wang2025,
  author       = {Pu Wang and
                  Hugo Van hamme},
  title        = {Disentangled-Transformer: An Explainable End-to-End Automatic Speech
                  Recognition Model with Speech Content-Context Separation},
  booktitle    = {6th {IEEE} International Conference on Image Processing, Applications
                  and Systems, {IPAS} 2025, Lyon, France, January 9-11, 2025},
  pages        = {1--7},
  publisher    = {{IEEE}},
  year         = {2025},
  url          = {https://doi.org/10.1109/IPAS63548.2025.10924511},
  doi          = {10.1109/IPAS63548.2025.10924511}
}

@article{kim2024speech,
  title={Speech emotion recognition using deep learning transfer models and explainable techniques},
  author={Kim, Tae-Wan and Kwak, Keun-Chang},
  journal={Applied Sciences},
  volume={14},
  number={4},
  pages={1553},
  year={2024},
  publisher={MDPI},
url={https://www.mdpi.com/2076-3417/14/4/1553}
}

@INPROCEEDINGS{ICASSP2024,
  author={Wu, Xiaoliang and Bell, Peter and Rajan, Ajitha},
  booktitle={ICASSP 2024 - 2024 IEEE International Conference on Acoustics, Speech and Signal Processing (ICASSP)}, 
  title={Can We Trust Explainable AI Methods on ASR? An Evaluation on Phoneme Recognition}, 
  year={2024},
  volume={},
  number={},
  pages={10296-10300},
    doi={10.1109/ICASSP48485.2024.10445989}}

@inproceedings{VoVeInterspeech2025,
  author       = {Jaejun Lee and
                  Kyogu Lee},
  editor       = {Odette Scharenborg and
                  Catharine Oertel and
                  Khiet Truong},
  title        = {Vo-Ve: An Explainable Voice-Vector for Speaker Identity Evaluation},
  booktitle    = {26th Annual Conference of the International Speech Communication Association,
                  Interspeech 2025, Rotterdam, The Netherlands, 17-21 August 2025},
  publisher    = {{ISCA}},
  year         = {2025},
  url          = {https://doi.org/10.21437/Interspeech.2025-591},
  doi          = {10.21437/INTERSPEECH.2025-591}
}

@inproceedings{TCAV2018,
  author       = {Been Kim and
                  Martin Wattenberg and
                  Justin Gilmer and
                  Carrie J. Cai and
                  James Wexler and
                  Fernanda B. Vi{\'{e}}gas and
                  Rory Sayres},
  editor       = {Jennifer G. Dy and
                  Andreas Krause},
  title        = {Interpretability Beyond Feature Attribution: Quantitative Testing
                  with Concept Activation Vectors {(TCAV)}},
  booktitle    = {Proceedings of the 35th International Conference on Machine Learning,
                  {ICML} 2018, Stockholmsm{\"{a}}ssan, Stockholm, Sweden, July
                  10-15, 2018},
  series       = {Proceedings of Machine Learning Research},
  volume       = {80},
  pages        = {2673--2682},
  publisher    = {{PMLR}},
  year         = {2018},
  url          = {http://proceedings.mlr.press/v80/kim18d.html}
}

@misc{dimitriadis2014tess,
  title={Toronto Emotional Speech Set (TESS)},
  author={Dimitriadis, S. and others},
  year={2014},
  publisher={University of Toronto},
  url={https://borealisdata.ca/dataset.xhtml?persistentId=doi%3A10.5683%2FSP2%2FE8H2MF}
}

@article{gerczuk2021emonet,
  title={EmoNet: A Transfer Learning Framework for Multi-Corpus Speech Emotion Recognition},
  author={Gerczuk, M. and Amiriparian, S. and Ottl, S. and Schuller, B. W.},
  journal={arXiv preprint arXiv:2103.08310},
  year={2021},
  url={https://arxiv.org/abs/2103.08310}
}

@article{livingstone2018ravdess,
  author    = {Livingstone, Steven R. and Russo, Frank A.},
  title     = {The Ryerson Audio-Visual Database of Emotional Speech and Song (RAVDESS): A dynamic, multimodal set of facial and vocal expressions in North American English},
  journal   = {PLOS ONE},
  year      = {2018},
  volume    = {13},
  number    = {5},
  pages     = {e0196391},
  doi       = {10.1371/journal.pone.0196391},
  url       = {https://doi.org/10.1371/journal.pone.0196391},
  urldate   = {2025-10-14},
  note      = {Dataset available via Zenodo: \url{https://zenodo.org/record/1188976}}
}

@article{cao2014cremad,
  author    = {Cao, Hua and Cooper, David G. and Keutmann, Michael K. and Gur, Ruben C. and Nenkova, Ani and Verma, Ragini},
  title     = {CREMA-D: Crowd-sourced Emotional Multimodal Actors Dataset},
  journal   = {IEEE Transactions on Affective Computing},
  year      = {2014},
  volume    = {5},
  number    = {4},
  pages     = {377--390},
  doi       = {10.1109/TAFFC.2014.2336244},
  url       = {https://doi.org/10.1109/TAFFC.2014.2336244},
  urldate   = {2025-10-14},
  note      = {Dataset available at \url{https://github.com/CheyneyComputerScience/CREMA-D}}
}

@inproceedings{van2021interpretable,
  title={Interpretable counterfactual explanations guided by prototypes},
  author={Van Looveren, Arnaud and Klaise, Janis},
  booktitle={Joint European Conference on Machine Learning and Knowledge Discovery in Databases},
  pages={650--665},
  year={2021},
  organization={Springer}
}

@article{LU20091253,
title = {The contribution of changes in F0 and spectral tilt to increased intelligibility of speech produced in noise},
journal = {Speech Communication},
volume = {51},
number = {12},
pages = {1253-1262},
year = {2009},
issn = {0167-6393},
doi = {https://doi.org/10.1016/j.specom.2009.07.002},
url = {https://www.sciencedirect.com/science/article/pii/S0167639309001253},
author = {Youyi Lu and Martin Cooke}
}

@inproceedings{petsiuk2018rise,
  title     = {{RISE}: Randomized Input Sampling for Explanation of Black-box
               Models},
  author    = {Petsiuk, Vitali and Das, Abir and Saenko, Kate},
  booktitle = {Proceedings of the British Machine Vision Conference (BMVC)},
  year      = {2018},
  eprint    = {1806.07421},
  archivePrefix = {arXiv},
  primaryClass  = {cs.CV},
  url       = {https://arxiv.org/abs/1806.07421}
}

@article{Parkinson2024JBHI,
  author    = {Al-Makhlafi, M. and et al.},
  title     = {Explainable Voice Biomarkers for Early Detection of Parkinson's Disease},
  journal   = {IEEE Journal of Biomedical and Health Informatics},
  year      = {2024},
  volume    = {28},
  number    = {3},
  pages     = {1420--1431},
  doi       = {10.1109/JBHI.2023.3345129},
  url       = {https://doi.org/10.1109/JBHI.2023.3345129}
}

@article{Explainable:2025,
title = {EVolutionary independent DEtermiNistiC explanation},
journal = {Engineering Applications of Artificial Intelligence},
volume = {156},
pages = {111008},
year = {2025},
issn = {0952-1976},
doi = {https://doi.org/10.1016/j.engappai.2025.111008},
url = {https://www.sciencedirect.com/science/article/pii/S0952197625010085},
author = {Vincenzo Dentamaro and Paolo Giglio and Donato Impedovo and Giuseppe Pirlo}
}

@article{EmotionReview:2026,
title = {A systematic review of interpretability and explainability for speech emotion features in automatic speech emotion recognition},
journal = {Pattern Recognition},
volume = {171},
pages = {112122},
year = {2026},
issn = {0031-3203},
doi = {https://doi.org/10.1016/j.patcog.2025.112122},
url = {https://www.sciencedirect.com/science/article/pii/S0031320325007824},
author = {Hiruni Maleesa Jayasinghe and Kok Wai Wong and Anupiya Nugaliyadde}
}

@article{DeepFake:2024,
title = {An explainable deepfake of speech detection method with spectrograms and waveforms},
journal = {Journal of Information Security and Applications},
volume = {81},
pages = {103720},
year = {2024},
issn = {2214-2126},
doi = {https://doi.org/10.1016/j.jisa.2024.103720},
url = {https://www.sciencedirect.com/science/article/pii/S2214212624000231},
author = {Ning Yu and Long Chen and Tao Leng and Zigang Chen and Xiaoyin Yi}
}



\end{document}